\documentclass{article}

\usepackage{microtype}
\usepackage{graphicx}
\usepackage{subcaption}
\usepackage{booktabs,adjustbox,placeins} 

\usepackage{hyperref}

\usepackage[preprint]{icml2026}

\usepackage{amsmath}
\usepackage{amssymb}
\usepackage{mathtools}
\usepackage{amsthm}
\usepackage{multirow}

\usepackage[capitalize,noabbrev]{cleveref}

\theoremstyle{plain}

\theoremstyle{definition}

\theoremstyle{remark}

\usepackage[textsize=tiny]{todonotes}

\icmltitlerunning{How Far Must Gradients Travel in Fast-Weight Language Models?}

\begin{document}

\twocolumn[
  \icmltitle{How Far Must Gradients Travel in Fast-Weight Language Models?}



  \icmlsetsymbol{equal}{*}

  \begin{icmlauthorlist}
    \icmlauthor{Marcus Armstrong}{uh}
  \end{icmlauthorlist}

  \icmlaffiliation{uh}{Department of Computer Science, University of Houston, Houston, TX, USA}

  \icmlcorrespondingauthor{Marcus Armstrong}{miarmstr@cougarnet.uh.edu}

  \icmlkeywords{Fast Weights, Linear Attention, Truncated BPTT, Constant-Memory Training, Delta Rule}
  \vskip 0.3in
]



\printAffiliationsAndNotice{}  
\begin{abstract}
Linear-time fast-weight language models compress context into a fixed $O(1)$ inference state, yet standard training still backpropagates across all $L$ tokens, incurring $O(L)$ activation memory or multi-pass checkpointing. We ask how far temporal gradients must travel when exact forward memory propagates across $C$-token chunks while backward gradients terminate at chunk boundaries via \texttt{stop\_gradient}. Under this decoupled regime (\textbf{DUCK}: \textbf{D}ecoupled \textbf{U}pdates for \textbf{C}hunkwise \textbf{K}ey-Value Memory), zero cross-chunk Jacobians enable single-pass streaming accumulation (\textbf{Stream $O(1)$}) with strictly constant activation memory in $L$. Across FineWeb-Edu ($10\text{M}$--$125\text{M}$ parameters, up to $500\text{M}$ tokens and $L=2048$) and 3-seed Multi-Query Associative Recall (MQAR), we show four results: (1) truncation cost drops consistently with $C \in \{64, 128, 256\}$ at $45\text{M}$ (3 seeds: $+8.8\% \to +3.6\% \to +1.0\%$) and $125\text{M}$ ($+9.1\% \to +3.9\% \to +1.1\%$); (2) post-boundary $L=2048$ evaluation ($\text{pos} \ge 1024$) confirms confound-free decay ($+14.9\% \to +1.2\%$ across $C=64$--$512$); (3) 3-seed $500\text{M}$-token training separates $C=64$ ($+11.9\%$) from $C=128$ ($+2.5\%$); and (4) decoupling transfers across RetNet, GLA, Additive DUCK, and Gated Delta-DUCK ($+22$--$+27\text{ PPL}$ survival), with Delta-DUCK retaining $98.7\%$--$99.9\%$ MQAR recall at $d=512$ across eight boundaries. On 125M BF16 RTX 6000 Ada benchmarks ($B=8$), \textbf{Stream $O(1)$} beats matched-$C$ checkpointing ($1.28\times$--$5.39\times$ lower memory at $L=16384$, $1.19\times$--$1.29\times$ faster), surpasses cuDNN FlashAttention at $L=8192$ ($29.3\times$ lower memory, $1.17\times$ faster at $C=128$; $15.2\times$ lower, $1.33\times$ faster at $C=256$), and trains flat under a $2.0\text{ GB}$ temporary activation budget at $L=16384$ where FlashAttention and Flash + Checkpointing run out of memory.
\end{abstract}

\section{Introduction}
\label{sec:intro}

Softmax self-attention \citep{vaswani2017attention} provides strong token-level recall at the cost of $O(L^2)$ attention compute during prefill and an $O(L)$ key-value cache during autoregressive decoding. IO-aware kernels such as FlashAttention \citep{dao2023flashattention2} avoid materializing the $O(L^2)$ attention matrix, yet activation memory across projections, feed-forward blocks, and residual streams still grows linearly with sequence length $L$, reaching $29.89\text{ GB}$ at $125\text{M}$ parameters ($B=8, L=8192$, BF16) and exhausting 48 GB VRAM at $L=16384$.

Linear-time fast-weight language models \citep{katharopoulos2020transformers, schlag2021linear, sun2023retentive, yang2024gated, yang2024gateddeltanet} and structured state-space models \citep{gu2023mamba, dao2024transformers} replace the growing key-value cache with a fixed-size state matrix $M_t \in \mathbb{R}^{d_h \times d_h}$ per head, giving $O(L)$ prefill and $O(1)$ decoding state. During training, however, these architectures still backpropagate through time (BPTT) across all $L$ tokens. Uncheckpointed full-BPTT recurrences retain $O(N_L L D)$ activations and hit OOM by $L=4096$--$8192$ ($B=8$). Chunk-boundary gradient checkpointing \citep{chen2016training} reduces intra-chunk activation storage, yet exact full BPTT must still pin all $N = L / C$ boundary states in $O(L / C)$ memory and execute a second forward pass per chunk during backpropagation.

This systems bottleneck motivates an empirical question: \emph{how far must backward gradients actually travel in fast-weight language models when exact associative memory continues to propagate forward across the entire sequence?}

\begin{figure*}[t]
\centering
\includegraphics[width=0.94\textwidth]{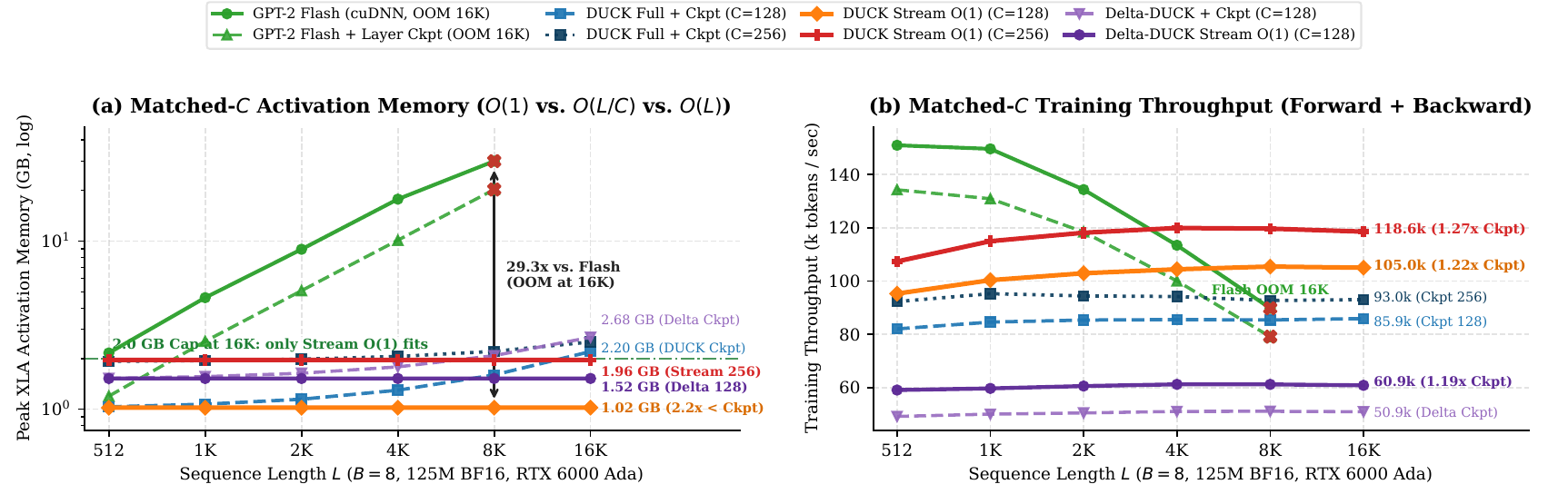}
\caption{\textbf{Matched-$C$ training activation memory and throughput at $B=8$ (125M BF16, NVIDIA RTX 6000 Ada, JAX 0.12.1 XLA \texttt{memory\_analysis()}).} \textbf{(a)} Peak temporary activation memory across $L \in \{512, \dots, 16384\}$. Both cuDNN FlashAttention ($60.8\text{ GiB}$) and Flash + Layer Checkpointing ($39.4\text{ GiB}$) hit OOM at $L=16384$, while Full-BPTT + Chunk Checkpointing scales as $O(L/C)$ to $2.20$--$3.08\text{ GB}$ (DUCK) and $2.68$--$4.68\text{ GB}$ (Delta-DUCK). \textbf{Stream $O(1)$} stays strictly flat across all $L$ ($1.02\text{ GB}$ at $C=128$; $1.96\text{ GB}$ at $C=256$); under a $2.0\text{ GB}$ temporary activation budget (excluding static parameters and optimizer states) at $L=16384$, only \textbf{Stream $O(1)$} fits. \textbf{(b)} End-to-end throughput. At matched $C$, \textbf{Stream $O(1)$} consistently beats chunk checkpointing by $1.19\times$--$1.29\times$ across both architectures and exceeds cuDNN FlashAttention at $L=8192$ ($105.4\text{k}$ at $C=128$, $119.7\text{k}$ at $C=256$ vs.\ $89.8\text{k}$ tok/s).}
\label{fig:hero_systems}
\end{figure*}

To isolate this tradeoff, we study \textbf{DUCK} (\textbf{D}ecoupled \textbf{U}pdates for \textbf{C}hunkwise \textbf{K}ey-Value Memory), which executes exact recurrent memory updates forward across $C$-token chunks while placing \texttt{stop\_gradient} on the carried state at every chunk boundary. Readout projections remain fully differentiable with respect to the carried long-range state $\bar{M}_{n-1}$, whereas write gradients remain bounded to $C$ tokens. Because $\partial \mathcal{L}_m / \partial \mathcal{S}_n = 0$ for all $m > n$, the full-sequence gradient decomposes into $N$ independent local backward passes accumulated in a single forward scan (\textbf{Stream $O(1)$}), holding activation memory strictly constant in $L$ with zero recomputation passes (Figure~\ref{fig:hero_systems}).

Through controlled empirical and systems experiments on FineWeb-Edu \citep{penedo2024fineweb} ($10\text{M}$--$125\text{M}$ parameters, up to $500\text{M}$ tokens and $L=2048$) and variable-distance Multi-Query Associative Recall (MQAR; \citealt{arora2023zoology}), we provide four core contributions:

\begin{enumerate}
    \item \textbf{Matched-$C$ Systems Frontier Through $L=16384$.} Separating linear-recurrence gains from gradient-decoupling gains at $125\text{M}$ BF16 ($B=8$), \textbf{Stream $O(1)$} strictly outperforms matched-$C$ chunk-checkpointed Full-BPTT on both memory ($1.28\times$--$4.45\times$ lower for DUCK and $1.20\times$--$5.39\times$ lower for Delta-DUCK at $L=16384$) and throughput ($1.19\times$--$1.29\times$ faster). Combined with linear fast-weight recurrence, DUCK \textbf{Stream $O(1)$} beats cuDNN FlashAttention on both axes at $L=8192$ ($29.3\times$ lower memory and $1.17\times$ faster at $C=128$; $15.2\times$ lower and $1.33\times$ faster at $C=256$) and remains under $2.0\text{ GB}$ of temporary activation memory at $L=16384$, where both FlashAttention and Flash + Checkpointing hit OOM.
    \item \textbf{Multi-Seed Horizon Decay and Confound-Free $L=2048$ Per-Position Analysis.} Controlled 3-seed sweeps at $L=512$ ($100\text{M}$ tokens) show consistent penalty decay across $C \in \{64, 128, 256\}$ at $45\text{M}$ ($+8.8\% \to +3.6\% \to +1.0\%$) and $125\text{M}$ ($+9.1\% \to +3.9\% \to +1.1\%$). Evaluating strictly on post-boundary tokens ($\text{pos} \ge 1024$) at $L=2048$ eliminates the $C \to L$ chunk-0 confound and confirms monotonic decay ($+14.9\% \to +6.2\% \to +2.9\% \to +1.2\%$ across $C=64$--$512$).
    \item \textbf{3-Seed $500\text{M}$-Token Divergence ($C=64$ vs.\ $C=128$).} Scaling $45\text{M}$ training to $500\text{M}$ tokens ($\approx 12$ tokens/param) across three seeds separates $C=64$, whose penalty widens from $+8.8\%$ to $+11.9\% \pm 1.8\%$, from $C=128$, whose penalty narrows to $+2.5\% \pm 0.3\%$ (and $+2.9\%$ for Gated Delta-DUCK) while lifting zero-shot LAMBADA accuracy to $7.1\%$--$7.6\%$.
    \item \textbf{Cross-Architecture Generality and Off-Floor MQAR Recall.} Chunkwise \texttt{stop\_gradient} behaves uniformly across RetNet ($+6.2\%$), GLA ($+6.7\%$), Additive DUCK ($+8.8\%$), and Gated Delta-DUCK ($+8.3\%$) with $+22$ to $+27\text{ PPL}$ of cross-chunk state-reset survival. On 3-seed variable-distance MQAR ($L=1024, d \in \{32 \dots 512\}$), Gated Delta-DUCK achieves $99.41\%$ ($C=64$), $99.74\%$ ($C=128$), and $99.94\%$ ($C=256$) exact recall versus $99.99\%$ Full BPTT and $96.17\%$ RoPE GPT-2, maintaining $98.66\%$ exact recall at $d=512$ across eight detached boundaries.
\end{enumerate}

\section{Related Work}
\label{sec:related}

\paragraph{Linear Attention, Fast Weights, and State-Space Models.}
Positive-kernel linear attention \citep{katharopoulos2020transformers} casts causal attention as a recurrent fast-weight memory \citep{schmidhuber1992learning, schlag2021linear} with $O(L)$ prefill and $O(1)$ decoding state. Subsequent designs add fixed multi-scale decay (RetNet; \citealt{sun2023retentive}), data-dependent forget gates (GLA; \citealt{yang2024gated}), structured state-space duality (Mamba/Mamba-2; \citealt{gu2023mamba, dao2024transformers}), and error-correcting Householder delta updates via chunkwise WY factorizations (DeltaNet and Gated DeltaNet; \citealt{yang2024parallelizing, yang2024gateddeltanet}). All of these models preserve full-sequence BPTT across chunks during training. We evaluate chunk-boundary gradient decoupling directly across RetNet, GLA, additive fast weights, and Gated Delta-Rule memory under identical optimization.

\paragraph{Truncated BPTT, Recurrent Memory Transformers, and Stateful Training.}
Classical truncated BPTT (TBPTT; \citealt{williams1990efficient}) and unbiased randomized truncation \citep{tallec2017unbiasing} bound temporal gradients in sequential RNNs without dense intra-chunk matrix parallelism. Segment-recurrent Transformers carry state across detached windows via explicit cached key-value buffers (Transformer-XL; \citealt{dai2019transformer}), prepended memory tokens (Recurrent Memory Transformers; \citealt{bulatov2022recurrent}), or cross-attended recurrent cell states (Block-Recurrent Transformers; \citealt{hutchins2022block}), whereas RWKV \citep{peng2023rwkv} carries vector-valued channel states across sequential training chunks. Test-time training (TTT; \citealt{sun2024learning}) and Titans \citep{behrouz2024titans} update inner-loop neural states online while preserving outer-loop BPTT across the sequence. Rather than proposing a new truncation estimator, our study systematically characterizes how far temporal gradients must travel in compressed matrix fast weights ($M_n \in \mathbb{R}^{d_h \times d_h}$), isolating per-position loss, state-reset survival, and exact MQAR recall as a function of $C$.

\paragraph{IO-Aware Attention and Activation Checkpointing.}
FlashAttention \citep{dao2023flashattention2} tiles softmax attention in SRAM to cut attention storage to $O(L)$ while leaving linear-layer and residual activations linear in $L$. Activation checkpointing \citep{chen2016training} and binomial tree rematerialization \citep{griewank2000algorithm} trade extra forward passes for lower memory; in chunked recurrences, chunk-boundary checkpointing still retains $O(L/C)$ pinned boundary states and executes $2\times$ forward compute. We benchmark \textbf{Stream $O(1)$} directly against matched-$C$ chunk checkpointing, cuDNN FlashAttention, and Flash + Layer Checkpointing up to $L=16384$ at $B=8$, decomposing linear-recurrence savings from gradient-decoupling savings explicitly.

\section{Method}
\label{sec:method}

We formulate chunkwise gradient decoupling across Additive DUCK and Gated Delta-DUCK, then contrast single-pass \textbf{Stream $O(1)$} execution against matched-$C$ chunk checkpointing.

\subsection{Unified Chunkwise Fast-Weight Formulations}
\label{sec:formulations}

An input sequence $X \in \mathbb{Z}^{B \times L}$ is partitioned into $N = L / C$ contiguous chunks of length $C$. Each layer applies pre-layer RMSNorm \citep{zhang2019root} and a residual depthwise causal convolution of width $3$,
\begin{equation}
    \tilde{h}_t = h_t + \sum_{r=0}^{2} w_r \odot h_{t-r},
    \label{eq:conv3}
\end{equation}
carrying a two-token buffer $c_{n-1} \in \mathbb{R}^{2 \times D}$ across chunk boundaries. Each layer projects $\tilde{h}_t$ into $H$ heads of width $d_h = D / H$, mixes tokens via state $M_t \in \mathbb{R}^{d_h \times d_h}$, projects out through $W_O$ with a learnable scalar gate $\alpha$, and applies a pre-norm GELU feed-forward block \citep{hendrycks2016gaussian}.

\paragraph{Additive DUCK.}
Using $\phi(u) = \text{ELU}(u) + 1$ \citep{katharopoulos2020transformers, clevert2015fast} and learned per-head decay $\lambda_h = \sigma(\gamma_h) \in (0, 1)$, Additive DUCK maintains fast weights $M_t \in \mathbb{R}^{d_h \times d_h}$ and normalizer $Z_t \in \mathbb{R}^{d_h}$ ($\epsilon = 10^{-4}$):
\begin{align}
    M_t &= \lambda_h M_{t-1} + k_t v_t^\top,\qquad Z_t = \lambda_h Z_{t-1} + k_t, \nonumber \\
    r_t &= \frac{M_t^\top q_t}{q_t^\top Z_t + \epsilon}.
    \label{eq:duck_recurrence}
\end{align}
Within chunk $n$ ($Q_n, K_n, V_n \in \mathbb{R}^{C \times d_h}$) given carried state $(M_{n-1}, Z_{n-1})$, Equation~\eqref{eq:duck_recurrence} executes via dense matmuls:
\begin{align}
    S_n &= (Q_n K_n^\top) \odot L^{\text{causal}}, \label{eq:duck_intra} \\
    R_n &= \frac{S_n V_n + (Q_n M_{n-1}) \odot l^{\text{start}}}{S_n \mathbf{1}_C + (Q_n Z_{n-1}) \odot l^{\text{start}} + \epsilon}, \label{eq:duck_readout} \\
    M_n &= \lambda_h^C M_{n-1} + (K_n \odot l^{\text{end}})^\top V_n, \nonumber \\
    Z_n &= \lambda_h^C Z_{n-1} + (K_n \odot l^{\text{end}})^\top \mathbf{1}_C, \label{eq:duck_state}
\end{align}
where $L^{\text{causal}}_{ij} = \lambda_h^{i-j}\mathbb{I}[i \ge j]$, $l^{\text{start}}_i = \lambda_h^{i+1}$, and $l^{\text{end}}_i = \lambda_h^{C-1-i}$ for $i, j \in \{0, \dots, C-1\}$.

\paragraph{Gated Delta-DUCK.}
To reduce key-value superposition interference, \textbf{Gated Delta-DUCK} replaces Equation~\eqref{eq:duck_recurrence} with a data-dependent gated delta rule \citep{yang2024parallelizing, yang2024gateddeltanet}. Queries and keys apply $\text{SiLU}$ followed by $L_2$ normalization ($\Vert{}q_t\Vert{}_2 = \Vert{}k_t\Vert{}_2 = 1$), with per-head forget gates $g_t = \sigma(W_g \tilde{h}_t + b_g)$ and write rates $\beta_t = \sigma(W_\beta \tilde{h}_t + b_\beta)$:
\begin{equation}
    M_t = g_t M_{t-1} + \beta_t k_t \left(v_t - g_t M_{t-1}^\top k_t\right)^\top, \quad r_t = M_t^\top q_t.
    \label{eq:delta_recurrence}
\end{equation}
Over each WY subchunk of size $c_b = \min(C, 64)$, let $\Gamma_i = \prod_{r=1}^{i} g_r$, $L^{\text{causal}}_{ij} = (\Gamma_i / \Gamma_j)\mathbb{I}[i \ge j]$, $L^{\text{strict}}_{ij} = (\Gamma_i / \Gamma_j)\mathbb{I}[i > j]$, and $l^{\text{end}}_i = \Gamma_{c_b} / \Gamma_i$. Solving the unit lower-triangular system
\begin{align}
    &\left(I + \mathrm{diag}(\beta)\left(L^{\text{strict}} \odot K K^\top\right)\right) U \nonumber \\
    &\qquad = \mathrm{diag}(\beta)\left(V - \mathrm{diag}(\Gamma)\, K M_{\text{prev}}\right)
    \label{eq:delta_wy}
\end{align}
yields exact dense readouts and state transitions:
\begin{align}
    R &= \mathrm{diag}(\Gamma)\, Q M_{\text{prev}} + \left((Q K^\top) \odot L^{\text{causal}}\right) U, \nonumber \\
    M_{\text{next}} &= \Gamma_{c_b} M_{\text{prev}} + (K \odot l^{\text{end}})^\top U.
    \label{eq:delta_out}
\end{align}
For $C > 64$, each $C$-token chunk executes $C / c_b$ exact WY subchunks sequentially with full intra-chunk differentiation.

\subsection{Decoupling Forward Memory and Stream $O(1)$ Execution}
\label{sec:streaming}

\begin{figure*}[t]
\centering
\includegraphics[width=0.92\textwidth]{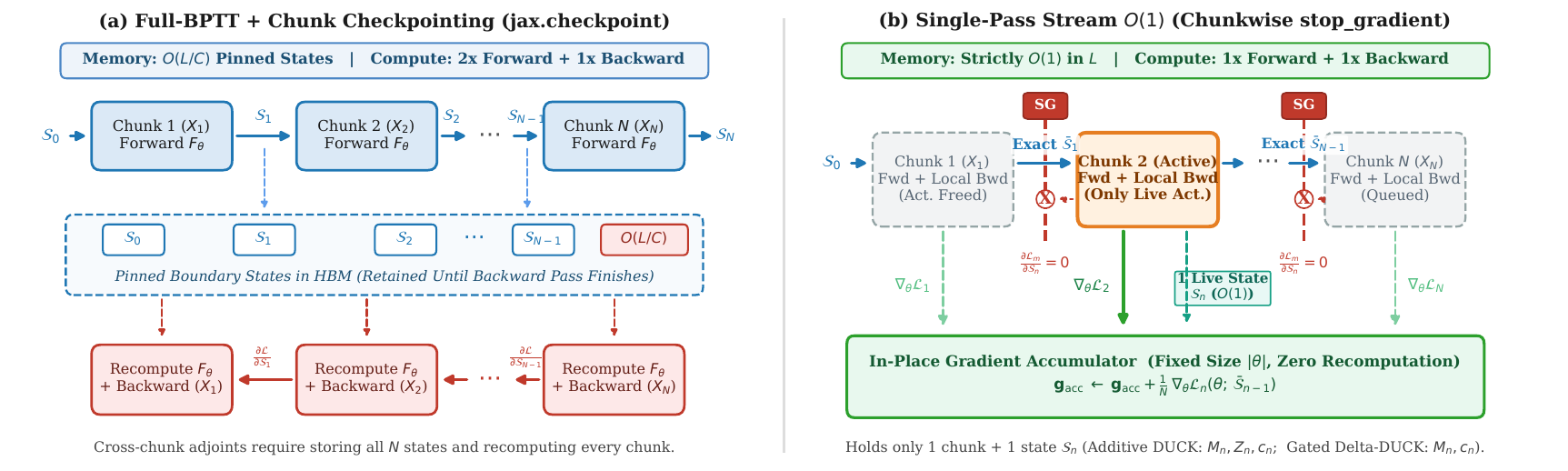}
\caption{\textbf{Execution graph contrast between matched-$C$ Full-BPTT Chunk Checkpointing and single-pass Stream $O(1)$.} \textbf{(a)} Chunk-boundary \texttt{jax.checkpoint} retains all $N = L / C$ boundary states in $O(L/C)$ HBM and recomputes every chunk forward pass during backpropagation ($2\times$ forward compute). \textbf{(b)} Chunkwise \texttt{stop\_gradient} sets $\partial \mathcal{L}_m / \partial \mathcal{S}_n = 0$ ($m > n$), enabling \textbf{Stream $O(1)$} to differentiate each chunk immediately into a fixed-size accumulator with strictly $O(1)$ activation memory in $L$ and zero recomputation.}
\label{fig:arch_stream}
\end{figure*}

Let $\mathcal{S}_n$ denote the full cross-chunk recurrent state across all $N_L$ layers ($\{(M_n^{(\ell)}, Z_n^{(\ell)}, c_n^{(\ell)})\}_{\ell=1}^{N_L}$ for Additive DUCK; $\{(M_n^{(\ell)}, c_n^{(\ell)})\}_{\ell=1}^{N_L}$ for Gated Delta-DUCK). At each boundary we carry $\mathcal{S}_{n-1}$ forward identically while detaching its backward Jacobian:
\begin{equation}
    \bar{\mathcal{S}}_{n-1} = \texttt{stop\_gradient}(\mathcal{S}_{n-1}).
    \label{eq:stop_grad}
\end{equation}
Every token in chunk $n$ reads exact historical memory from $\bar{M}_{n-1}$ with full gradients into readout weights ($W_Q, W_O$, FFN), while write weights ($W_K, W_V$, gates) differentiate exactly across all pairs within $C$ tokens and receive zero cross-chunk Jacobians ($\partial \mathcal{L}_m / \partial \mathcal{S}_n = 0$ for $m > n$). Because chunks decouple in reverse mode, the sequence gradient splits into $N$ independent local passes accumulated in one scan (\textbf{Stream $O(1)$}; Figure~\ref{fig:arch_stream}):
\begin{align}
    \nabla_\theta \mathcal{L}(\theta) &= \frac{1}{N} \sum_{n=1}^{N} \nabla_\theta \mathcal{L}_n\!\left(\theta;\, \bar{\mathcal{S}}_{n-1}\right), \nonumber \\
    \mathcal{S}_n &= F_\theta\!\left(X_n,\, \bar{\mathcal{S}}_{n-1}\right).
    \label{eq:streaming_grad}
\end{align}

Contrasting \textbf{Stream $O(1)$} against matched-$C$ \textbf{Full-BPTT + Chunk Checkpointing} highlights two exact structural advantages. First, chunk checkpointing still pins all $N = L / C$ boundary states in $O(N N_L B H d_h^2)$ memory until reverse traversal finishes, whereas \textbf{Stream $O(1)$} retains only one chunk's activations and one live state $\mathcal{S}_n$, locking peak memory invariant to $L$. Second, chunk checkpointing runs $2\times$ forward compute per step (state generation plus rematerialization), whereas \textbf{Stream $O(1)$} executes a single forward and backward pass per chunk; its sole overhead is $O(N |\theta|)$ in-place gradient-accumulator traffic, which amortizes cleanly over $B \cdot C$ tokens at realistic batch sizes ($B=8$) and $C \in \{128, 256\}$. Startup IEEE-754 FP32 tests verify that Equations~\eqref{eq:delta_wy}--\eqref{eq:delta_out} match token-by-token Gated Delta-Rule execution to $< 10^{-5}$ and that matched-$C$ checkpointing and \textbf{Stream $O(1)$} match reference gradients to $< 10^{-4}$ and $< 10^{-3}$, respectively (the $< 10^{-3}$ difference reflects detaching the $2$-token width-$3$ convolution buffer $c_{n-1}$ in \textbf{Stream $O(1)$} versus full-sequence convolution in the unstreamed reference).

\section{Empirical Scaling, Horizon Frontier, and Associative Recall}
\label{sec:experiments}

We evaluate chunkwise gradient decoupling on FineWeb-Edu \citep{penedo2024fineweb} ($V = 50{,}257$ GPT-2 BPE; \citealt{radford2019language}) and on variable-distance MQAR \citep{arora2023zoology}. All language models use AdamW \citep{loshchilov2019decoupled} ($\beta_1 = 0.9, \beta_2 = 0.95$, weight decay $0.01$, gradient clip $1.0$, $5\%$ warmup, cosine decay to $10\%$ peak LR) and depth-scaled residual initialization ($0.02 / \sqrt{2 N_L}$; Appendix~\ref{app:hyperparams}). We keep two data-sampling protocols strictly separated: a \textbf{sequential 3-seed protocol} stepping without replacement through $100\text{M}$ tokens (Table~\ref{tab:multiseed}), and a \textbf{random-offset protocol} sampling uniform start offsets per step so identical batch logic extends across $L=512$, $L=2048$, and $500\text{M}$-token suites (Table~\ref{tab:frontier_gen} and Section~\ref{sec:systems_scaling}).

\subsection{Controlled 3-Seed Scaling and Cross-Chunk Survival}
\label{sec:scaling}

Table~\ref{tab:multiseed} summarizes 3-seed validation perplexity from $10\text{M}$ to $125\text{M}$ parameters alongside the $125\text{M}$ state-reset ablation. Under identical optimization, \textbf{DUCK (Full BPTT)} matches matched GPT-2 across scales ($71.09 \pm 0.07$ vs.\ $70.52 \pm 0.27$ at $125\text{M}$) with $3.8\times$ lower seed variance and $6.5\%$ faster training. Detaching gradients at $C=64$ introduces a consistent $+6.7\%$ to $+9.2\%$ penalty while reducing $125\text{M}$ training time by $4.4\%$. Zeroing carried states $(M_{n-1}, Z_{n-1}) \leftarrow 0$ at chunk boundaries on 125M \textbf{DUCK (Chunk64)} degrades validation perplexity on chunks $1$--$7$ by $+21.74\text{ PPL}$ ($73.00 \to 94.74$) and degrades a 5-boundary repeated-clause copying probe by $+22.65\text{ PPL}$ ($730.82 \to 753.47$), confirming that readouts actively leverage historical associative memory even when write gradients never cross chunk boundaries.

\begin{table*}[t]
\centering
\caption{\textbf{Controlled 3-seed FineWeb-Edu scaling and 125M cross-chunk memory survival (sequential protocol, 100M tokens, $L=512$, FP32).} Top: mean $\pm$ std across seeds $\{42, 1337, 2026\}$. Bottom: zeroing $(M_{n-1}, Z_{n-1})$ at chunk boundaries on 125M DUCK (Chunk64, seed 42) confirms $+21.74\text{ PPL}$ of active associative survival across \texttt{stop\_gradient}.}
\label{tab:multiseed}
\vskip 0.05in
\begin{footnotesize}
\begin{sc}
\setlength{\tabcolsep}{4.5pt}
\begin{adjustbox}{max width=\textwidth}
\begin{tabular}{lccccc}
\toprule
Architecture & BPTT Horizon & 10M (4L) & 45M (6L) & 125M (12L) & 125M Time (s) \\
\midrule
Matched GPT-2 & Full ($L=512$) & $106.28 \pm 0.14$ & $74.52 \pm 0.30$ & $\mathbf{70.52 \pm 0.27}$ & $1{,}793.4$ \\
DUCK (Full BPTT) & Full ($L=512$) & $\mathbf{105.89 \pm 0.26}$ & $\mathbf{73.41 \pm 0.15}$ & $71.09 \pm 0.07$ & $1{,}676.1$ \\
\textbf{DUCK (Chunk64)} & \textbf{Local ($C=64$)} & $112.98 \pm 0.39$ & $79.88 \pm 0.02$ & $77.63 \pm 0.16$ & $\mathbf{1{,}602.5}$ \\
\textit{$\Delta$ (Chunk64 vs.\ Full)} & -- & $+7.09$ ($+6.7\%$) & $+6.47$ ($+8.8\%$) & $+6.54$ ($+9.2\%$) & $-73.6$ ($-4.4\%$) \\
\midrule
\multicolumn{2}{l}{\textbf{125M State-Reset Ablation (Chunk64, Seed 42)}} & \multicolumn{1}{c}{Carried $(M, Z)$} & \multicolumn{1}{c}{Reset $(M, Z=0)$} & \multicolumn{2}{c}{Survival Gain} \\
\midrule
\multicolumn{2}{l}{FineWeb Chunks 1--7 PPL / Repeated Clause (Ch.\ $0 \to 5$)} & $\mathbf{73.00}$ / $\mathbf{730.82}$ & $94.74$ / $753.47$ & \multicolumn{2}{c}{$\mathbf{+21.74}$ ($22.9\%$) / $\mathbf{+22.65}$} \\
\bottomrule
\end{tabular}
\end{adjustbox}
\end{sc}
\end{footnotesize}
\vskip -0.1in
\end{table*}

\subsection{Multi-Seed Chunk-Horizon Frontier and Architectural Generality}
\label{sec:frontier_gen}

Table~\ref{tab:frontier_gen} combines the chunk-horizon sweep ($C \in \{16, \dots, 512\}$ at 45M with 3 seeds for $C \ge 64$, and $C \in \{64, 128, 256, 512\}$ at 125M) with a controlled 4-family comparison across RetNet \citep{sun2023retentive}, GLA \citep{yang2024gated}, Additive DUCK, and Gated Delta-DUCK under identical 45M FP32 training ($100\text{M}$ tokens, $L=512$).

\begin{table*}[t]
\centering
\caption{\textbf{Chunk-horizon frontier (Part A) and cross-architecture generality (Part B) under the random-offset protocol (100M tokens, $L=512$, FP32).} Part A reports 3-seed mean $\pm$ std for 45M $C \in \{64, 128, 256, 512\}$ (seed 42 for $C=16, 32$ and 125M). Doubling $C$ consistently halves the truncation penalty at both scales while lifting 125M LAMBADA accuracy \citep{paperno2016lambada}. Part B (45M, seed 42) shows a tightly clustered $+6.2\%$--$+8.8\%$ penalty at $C=64$ and $+22$ to $+27\text{ PPL}$ survival across all four linear-time families; Gated Delta-DUCK at $C=128$ surpasses Full-BPTT GLA and RetNet. $^*$Evaluated at $C=64$ (Full) or $C=128$ boundaries.}
\label{tab:frontier_gen}
\vskip 0.05in
\begin{footnotesize}
\begin{sc}
\setlength{\tabcolsep}{3.8pt}
\begin{adjustbox}{max width=\textwidth}
\begin{tabular}{llcccccc}
\toprule
\multicolumn{8}{l}{\textbf{Part A: Chunk-Horizon Frontier at 45M (3 Seeds for $C \ge 64$) and 125M (Seed 42)}} \\
\midrule
Horizon $C$ & \multicolumn{2}{c}{45M Val PPL ($\Delta$ vs.\ Full)} & 45M Surv. & \multicolumn{2}{c}{125M Val PPL ($\Delta$ vs.\ Full)} & 125M LAMBADA & 125M Surv. \\
\midrule
$16$ / $32$ & \multicolumn{2}{c}{$93.71$ ($+22.6\%$) / $87.20$ ($+14.1\%$)} & $+71.2$ / $+43.4$ & \multicolumn{2}{c}{--} & -- & -- \\
$64$ & \multicolumn{2}{c}{$83.02 \pm 0.03$ ($+8.8\% \pm 0.1\%$)} & $+27.31$ & \multicolumn{2}{c}{$80.57$ ($+9.1\%$)} & $1.0\%$ & $+26.14$ \\
$\mathbf{128}$ & \multicolumn{2}{c}{$\mathbf{79.04 \pm 0.21}$ ($\mathbf{+3.6\% \pm 0.2\%}$)} & $+17.47$ & \multicolumn{2}{c}{$\mathbf{76.71}$ ($\mathbf{+3.9\%}$)} & $2.2\%$ & $+16.84$ \\
$\mathbf{256}$ & \multicolumn{2}{c}{$\mathbf{77.05 \pm 0.07}$ ($\mathbf{+1.0\% \pm 0.1\%}$)} & $+10.17$ & \multicolumn{2}{c}{$\mathbf{74.67}$ ($\mathbf{+1.1\%}$)} & $2.4\%$ & $+10.22$ \\
$512$ (Full) & \multicolumn{2}{c}{$76.31 \pm 0.07$ ($0.0\%$)} & -- & \multicolumn{2}{c}{$73.85$ ($0.0\%$)} & $3.0\%$ & $+33.22^*$ \\
\midrule
\multicolumn{8}{l}{\textbf{Part B: Cross-Architecture Generality at 45M Parameters (100M Tokens, $L=512$, Seed 42)}} \\
\midrule
Architecture & Horizon & Params & FineWeb PPL & $\Delta$ vs.\ Full & Cross-Chunk Surv. & LAMBADA Acc (PPL) & Passkey $L=256$ \\
\midrule
RetNet & Full / $C=64$ & $43.06\text{M}$ & $88.59$ / $94.12$ & $+6.2\%$ & $+24.98$ / $+21.99$ & $0.6\%$ / $0.4\%$ & $18{,}325$ / $20{,}244$ \\
GLA & Full / $C=64$ & $43.09\text{M}$ & $77.42$ / $82.62$ & $+6.7\%$ & $+27.91$ / $+23.78$ & $1.6\%$ / $1.0\%$ & $16{,}212$ / $14{,}527$ \\
Additive DUCK & Full / $C=64$ / $128$ & $41.49\text{M}$ & $76.41$ / $83.04$ / $79.28$ & $+8.7\%$ / $+3.8\%$ & $+26.02$ / $+17.61^*$ & -- & -- \\
\textbf{Gated Delta-DUCK} & \textbf{Full / $C=64$ / $128$} & $41.54\text{M}$ & $\mathbf{74.02}$ / $80.15$ / $\mathbf{77.24}$ & $+8.3\%$ / $+4.4\%$ & $\mathbf{+29.77}$ / $+24.51$ / $+15.51^*$ & $\mathbf{3.2\%}$ / $1.4\%$ / $1.8\%$ & $6{,}553$ / $10{,}932$ / $\mathbf{4{,}668}$ \\
\bottomrule
\end{tabular}
\end{adjustbox}
\end{sc}
\end{footnotesize}
\vskip -0.1in
\end{table*}

Two points stand out. First, across both $45\text{M}$ (with tight 3-seed standard deviations of $0.03$--$0.21\text{ PPL}$) and $125\text{M}$ scales, doubling $C$ cuts the relative truncation cost roughly in half ($+8.8\% \to +3.6\% \to +1.0\%$ at 45M; $+9.1\% \to +3.9\% \to +1.1\%$ at 125M). Evaluating strictly on the second half of each sequence ($\text{pos} \ge 256$, where all tokens lie past at least one boundary) preserves the same decay ($+10.4\% \to +4.2\% \to +1.3\%$ across seeds $1337, 2026$), which we examine more deeply at $L=2048$ in Section~\ref{sec:long_ctx}. Second, chunkwise \texttt{stop\_gradient} behaves consistently across fixed multi-scale decay (RetNet, $+6.2\%$), data-dependent forget gates (GLA, $+6.7\%$), additive fast weights ($+8.7\%$), and error-correcting delta updates ($+8.3\%$). \textbf{Gated Delta-DUCK} leads every linear baseline ($74.02\text{ PPL}$ Full, $3.2\%$ LAMBADA; $77.24\text{ PPL}$ at $C=128$, beating Full-BPTT GLA at $77.42$ and RetNet at $88.59$) and reduces $L=256$ passkey perplexity by $2.5\times$--$3.9\times$ relative to GLA and RetNet, though all 45M language models remain at $0.0\%$ exact match on 5-digit passkeys.

\subsection{Off-Floor Exact Associative Recall (3-Seed MQAR)}
\label{sec:mqar}

\begin{figure*}[t]
\centering
\includegraphics[width=0.94\textwidth]{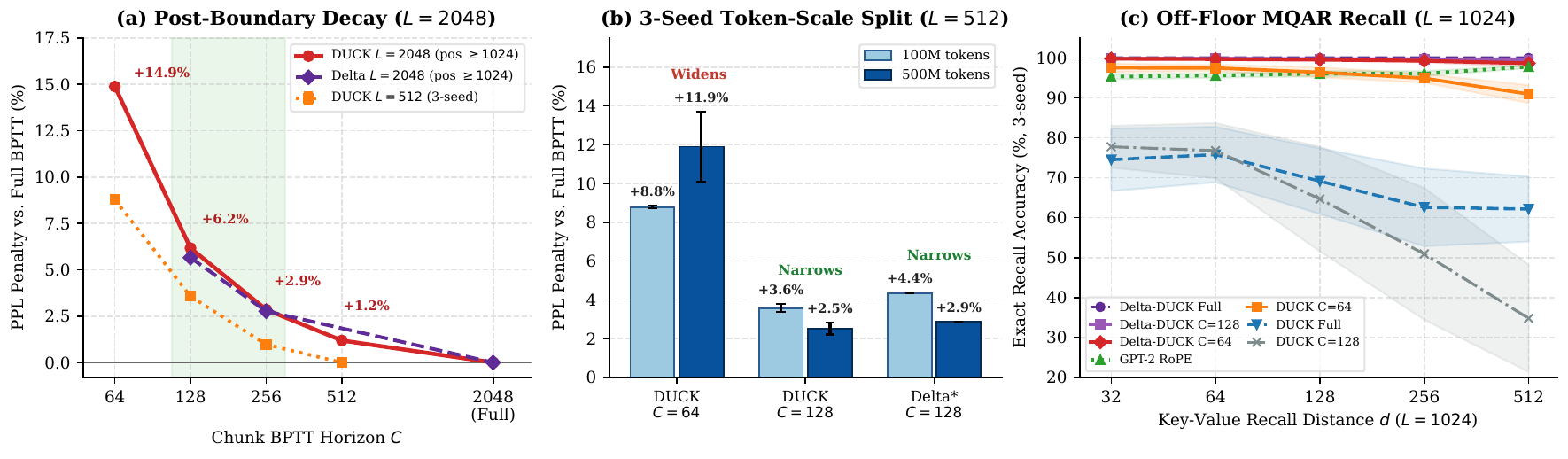}
\caption{\textbf{Confound-free horizon decay, 3-seed token-scale divergence, and off-floor associative recall.} \textbf{(a)} Post-boundary validation penalty ($\text{pos} \ge 1024$) at $L=2048$ (45M BF16) overlaid with the 3-seed $L=512$ frontier, confirming monotonic decay free of the $C \to L$ chunk-0 confound ($+14.9\% \to +6.2\% \to +2.9\% \to +1.2\%$). \textbf{(b)} 3-seed 100M vs.\ 500M token comparison ($L=512$): $C=64$ widens ($+8.8\% \to +11.9\% \pm 1.8\%$), whereas $C=128$ narrows ($+3.6\% \to +2.5\% \pm 0.3\%$ for DUCK; $+4.4\% \to +2.9\%$ for seed-42 Delta-DUCK$^*$). \textbf{(c)} 3-seed variable-distance MQAR ($L=1024$): Gated Delta-DUCK stays at $98.7\%$--$99.9\%$ exact recall even at $d=512$ across up to 8 detached boundaries.}
\label{fig:frontier_scaling}
\end{figure*}

Because 45M FineWeb-Edu models sit at $0.0\%$ exact match on 5-digit passkeys, zero-shot passkey retrieval cannot distinguish exact long-range recall under truncated gradients. We therefore evaluate a controlled variable-distance Multi-Query Associative Recall benchmark \citep{arora2023zoology} at $L=1024$ (2-layer $D=192$ models, $15$ unique key-value pairs per sequence across exact write-to-query distances $d \in \{32, 64, 128, 256, 512\}$, $3{,}000$ steps, $3$ seeds; Appendix~\ref{app:hyperparams}). Table~\ref{tab:mqar} and Figure~\ref{fig:frontier_scaling}(c) report held-out exact-match accuracy across distances.

\begin{table}[t]
\centering
\caption{\textbf{Off-floor variable-distance MQAR exact recall (\%, $L=1024$, mean $\pm$ std across 3 seeds).} Gated Delta-DUCK achieves $>99.4\%$ overall and $98.7\%$--$99.9\%$ recall at $d=512$ across up to 8 detached boundaries ($C=64$). Additive DUCK shows high optimization variance under superposition interference.}
\label{tab:mqar}
\vskip 0.05in
\begin{footnotesize}
\begin{sc}
\setlength{\tabcolsep}{2.2pt}
\begin{adjustbox}{max width=\columnwidth}
\begin{tabular}{lcccc}
\toprule
Model (Horizon) & Overall & $d=32$ & $d=128$ & $d=512$ \\
\midrule
GPT-2 RoPE (Full) & $96.17 \pm 0.50$ & $95.30$ & $96.08$ & $97.79 \pm 0.34$ \\
\midrule
DUCK (Full) & $68.84 \pm 8.17$ & $74.52$ & $69.15$ & $62.16 \pm 8.16$ \\
DUCK ($C=64$) & $95.46 \pm 1.25$ & $97.53$ & $96.42$ & $90.96 \pm 2.25$ \\
DUCK ($C=128$) & $60.99 \pm 10.9$ & $77.77$ & $64.67$ & $34.79 \pm 13.4$ \\
DUCK ($C=256$) & $88.75 \pm 4.52$ & $94.25$ & $91.67$ & $77.47 \pm 7.15$ \\
\midrule
\textbf{Delta-DUCK (Full)} & $\mathbf{99.99 \pm 0.00}$ & $100.0$ & $99.99$ & $\mathbf{99.99 \pm 0.01}$ \\
\textbf{Delta-DUCK ($C=64$)} & $99.41 \pm 0.26$ & $99.80$ & $99.56$ & $98.66 \pm 0.90$ \\
\textbf{Delta-DUCK ($C=128$)} & $99.74 \pm 0.20$ & $99.83$ & $99.75$ & $99.58 \pm 0.30$ \\
\textbf{Delta-DUCK ($C=256$)} & $\mathbf{99.94 \pm 0.05}$ & $99.99$ & $99.99$ & $\mathbf{99.85 \pm 0.14}$ \\
\bottomrule
\end{tabular}
\end{adjustbox}
\end{sc}
\end{footnotesize}
\vskip -0.1in
\end{table}

Table~\ref{tab:mqar} reveals a sharp mechanistic separation between memory rules. \textbf{Gated Delta-DUCK} solves variable-distance MQAR cleanly at every truncation horizon ($99.41\%$ at $C=64$, $99.74\%$ at $C=128$, $99.94\%$ at $C=256$ vs.\ $99.99\%$ Full BPTT and $96.17\%$ RoPE GPT-2). Even at $d=512$ with $C=64$, where every query-key pair crosses $7$ to $8$ \texttt{stop\_gradient} boundaries, Delta-DUCK retains $98.66\%$ exact match ($99.36\%$ across all cross-chunk queries). Once intra-chunk supervision teaches $W_K, W_V, W_Q$ to bind and query orthogonal normalized keys, error-correcting delta writes preserve exact retrieval far beyond the BPTT horizon. Because synthetic MQAR uses content-agnostic local writes, this result verifies state preservation across detached boundaries rather than selective long-range credit assignment, and does not guarantee natural-language retrieval (where 45M models remain at $0\%$ on 5-digit passkeys). By contrast, \textbf{Additive DUCK} exhibits erratic, high-variance accuracy ($61.0\%$ at $C=128$, $68.8\%$ Full, $95.5\%$ at $C=64$), reflecting optimization sensitivity under key-value superposition interference rather than a monotonic horizon trend.

\section{Matched-$C$ Systems, $L=2048$ Per-Position Loss, and 500M-Token Scaling}
\label{sec:systems_scaling}

\subsection{Matched-$C$ Memory and Throughput Through $L=16384$}
\label{sec:systems}

Table~\ref{tab:systems_b8} profiles deterministic XLA temporary activation memory (\texttt{compiled.memory\_analysis()}) and steady-state forward-plus-backward throughput for 125M BF16 models at $B=8$ across $L \in \{2048, 4096, 8192, 16384\}$ on a single NVIDIA RTX 6000 Ada GPU (48 GB VRAM, driver 595.99.02, JAX/jaxlib 0.12.1, cuDNN SDPA backend). Full $L=512, 1024$, uncheckpointed OOM baselines, and $B=1$ bandwidth-amortization profiles appear in Appendix~\ref{app:b1_memory}.

\begin{table*}[t]
\centering
\caption{\textbf{Matched-$C$ 125M BF16 activation memory (MB) and throughput (k tok/s) at $B=8$ on a single NVIDIA RTX 6000 Ada GPU (JAX 0.12.1).} Comparing \textbf{Stream $O(1)$} against matched-$C$ Full-BPTT Chunk Checkpointing isolates the direct benefit of chunkwise \texttt{stop\_gradient}: strictly $O(1)$ memory ($1.28\times$--$5.39\times$ lower at $L=16384$) and $1.19\times$--$1.29\times$ higher throughput across every horizon $C \in \{64, 128, 256\}$. Both cuDNN FlashAttention and Flash + Layer Checkpointing exhaust 48 GB VRAM at $L=16384$ (uncheckpointed Naive GPT-2 and Delta-DUCK OOM at $L=4096$; uncheckpointed DUCK Full and Standard Chunk64 OOM at $L=8192$, Appendix~\ref{app:b1_memory}).}
\label{tab:systems_b8}
\vskip 0.05in
\begin{footnotesize}
\begin{sc}
\setlength{\tabcolsep}{3.5pt}
\begin{adjustbox}{max width=\textwidth}
\begin{tabular}{llcccccccc}
\toprule
& & \multicolumn{2}{c}{$L=2048$} & \multicolumn{2}{c}{$L=4096$} & \multicolumn{2}{c}{$L=8192$} & \multicolumn{2}{c}{$L=16384$} \\
\cmidrule(lr){3-4} \cmidrule(lr){5-6} \cmidrule(lr){7-8} \cmidrule(lr){9-10}
125M BF16 Execution Graph ($B=8$) & Scaling & Act.\ MB & k tok/s & Act.\ MB & k tok/s & Act.\ MB & k tok/s & Act.\ MB & k tok/s \\
\midrule
GPT-2 (cuDNN Flash) & $O(L)$ & $8{,}936.9$ & $\mathbf{134.3}$ & $17{,}756.7$ & $113.4$ & $29{,}892.7$ & $89.8$ & \multicolumn{2}{c}{OOM ($60.8\text{ GiB}$)} \\
GPT-2 (cuDNN Flash + Layer Ckpt) & $O(L)$ & $5{,}072.1$ & $118.4$ & $10{,}121.9$ & $100.0$ & $20{,}266.0$ & $79.1$ & \multicolumn{2}{c}{OOM ($39.4\text{ GiB}$)} \\
\midrule
DUCK Full + Chunk Ckpt ($C=64$) & $O(L/C)$ & $946.0$ & $63.0$ & $1{,}272.1$ & $62.7$ & $1{,}875.3$ & $62.9$ & $3{,}081.8$ & $63.5$ \\
\textbf{DUCK Stream $O(1)$ ($C=64$)} & $\mathbf{O(1)}$ & $\mathbf{691.7}$ & $75.6$ & $\mathbf{691.8}$ & $76.3$ & $\mathbf{692.1}$ & $76.4$ & $\mathbf{692.6}$ & $76.4$ \\
DUCK Full + Chunk Ckpt ($C=128$) & $O(L/C)$ & $1{,}146.9$ & $85.4$ & $1{,}297.7$ & $85.5$ & $1{,}599.5$ & $85.4$ & $2{,}203.0$ & $85.9$ \\
\textbf{DUCK Stream $O(1)$ ($C=128$)} & $\mathbf{O(1)}$ & $1{,}021.2$ & $102.9$ & $1{,}021.3$ & $104.4$ & $1{,}021.6$ & $105.4$ & $1{,}022.1$ & $105.0$ \\
DUCK Full + Chunk Ckpt ($C=256$) & $O(L/C)$ & $1{,}984.0$ & $94.4$ & $2{,}059.5$ & $94.2$ & $2{,}210.5$ & $92.7$ & $2{,}512.5$ & $93.0$ \\
\textbf{DUCK Stream $O(1)$ ($C=256$)} & $\mathbf{O(1)}$ & $1{,}962.4$ & $118.1$ & $1{,}962.5$ & $\mathbf{119.9}$ & $1{,}962.7$ & $\mathbf{119.7}$ & $1{,}963.2$ & $\mathbf{118.6}$ \\
\midrule
Delta-DUCK Full + Ckpt ($C=64$) & $O(L/C)$ & $1{,}133.0$ & $46.4$ & $1{,}430.2$ & $46.4$ & $2{,}340.4$ & $46.7$ & $4{,}680.4$ & $46.7$ \\
\textbf{Delta-DUCK Stream $O(1)$ ($C=64$)} & $\mathbf{O(1)}$ & $866.8$ & $57.9$ & $867.0$ & $58.0$ & $867.2$ & $58.2$ & $867.7$ & $58.1$ \\
Delta-DUCK Full + Ckpt ($C=128$) & $O(L/C)$ & $1{,}637.5$ & $50.5$ & $1{,}786.1$ & $51.1$ & $2{,}083.4$ & $51.1$ & $2{,}677.9$ & $50.9$ \\
\textbf{Delta-DUCK Stream $O(1)$ ($C=128$)} & $\mathbf{O(1)}$ & $1{,}523.7$ & $60.6$ & $1{,}523.8$ & $61.2$ & $1{,}524.0$ & $61.2$ & $1{,}524.5$ & $60.9$ \\
Delta-DUCK Full + Ckpt ($C=256$) & $O(L/C)$ & $2{,}843.9$ & $55.3$ & $2{,}918.3$ & $55.6$ & $3{,}067.0$ & $55.3$ & $3{,}364.5$ & $55.2$ \\
\textbf{Delta-DUCK Stream $O(1)$ ($C=256$)} & $\mathbf{O(1)}$ & $2{,}805.5$ & $66.6$ & $2{,}805.7$ & $67.2$ & $2{,}805.9$ & $67.0$ & $2{,}806.4$ & $66.8$ \\
\bottomrule
\end{tabular}
\end{adjustbox}
\end{sc}
\end{footnotesize}
\vskip -0.1in
\end{table*}

Table~\ref{tab:systems_b8} and Figure~\ref{fig:hero_systems} cleanly separate two orthogonal effects:
\begin{enumerate}
    \item \textbf{Pure Gradient-Decoupling Gain (Matched-$C$ Stream $O(1)$ vs.\ Chunk Checkpointing).} Holding architecture and chunk size $C$ identical, \textbf{Stream $O(1)$} strictly dominates Full-BPTT Chunk Checkpointing on both axes at every tested $L$ and $C$. At $L=16384$, Additive DUCK \textbf{Stream $O(1)$} cuts activation memory by $4.45\times$ ($C=64$), $2.16\times$ ($C=128$), and $1.28\times$ ($C=256$) while running $1.20\times$, $1.22\times$, and $1.27\times$ faster. Gated Delta-DUCK shows the exact same matched-$C$ advantage: $5.39\times$, $1.76\times$, and $1.20\times$ lower memory with $1.25\times$, $1.19\times$, and $1.21\times$ higher throughput.
    \item \textbf{Iso-Memory and FlashAttention Attribution.} At $L=8192$, DUCK \textbf{Stream $O(1)$} uses $29.3\times$ ($C=128$) and $15.2\times$ ($C=256$) less activation memory than cuDNN FlashAttention ($29{,}892.7\text{ MB}$) while running $1.17\times$ and $1.33\times$ faster ($105.4\text{k}$ and $119.7\text{k}$ vs.\ $89.8\text{k}$ tok/s). Decomposing the $29.3\times$ factor at $C=128$, switching from softmax attention to chunk-checkpointed linear recurrence supplies $18.7\times$ ($29{,}892.7 \to 1{,}599.5\text{ MB}$), and replacing checkpointing with \textbf{Stream $O(1)$} adds a further $1.57\times$ memory reduction ($2.16\times$ at $L=16384$) plus a $1.23\times$ throughput boost ($85.4\text{k} \to 105.4\text{k}$ tok/s). Under a $2.0\text{ GB}$ temporary activation budget (excluding static parameters and optimizer states) at $L=16384$, zero FlashAttention or chunk-checkpointed Full-BPTT graphs fit, whereas all three DUCK \textbf{Stream $O(1)$} horizons train at up to $118.6\text{k}$ tok/s; under a $2.5\text{ GB}$ activation budget, \textbf{Stream $O(1)$} fits $C=256$ ($1.96\text{ GB}, 118.6\text{k}$ tok/s), running $1.38\times$ faster than the fastest fitting checkpoint graph ($C=128$, $2.20\text{ GB}, 85.9\text{k}$ tok/s). Pure-JAX Delta-DUCK \textbf{Stream $O(1)$} cuts activation memory $10.7\times$--$34.5\times$ below FlashAttention at $L=8192$ while running at $65\%$--$75\%$ of FlashAttention throughput due to un-fused FP32 triangular solves.
\end{enumerate}

\subsection{$L=2048$ Training and Per-Position Boundary Analysis}
\label{sec:long_ctx}

Evaluating average perplexity as $C \to L$ at $L=512$ conflates horizon decay with the growing fraction of tokens inside chunk $0$ that suffer zero truncation. To isolate true cross-boundary truncation cost, Table~\ref{tab:long_chinchilla} (Part A) trains 45M BF16 models directly at $L=2048$ ($100\text{M}$ tokens, $B=8$) across $C \in \{64, 128, 256, 512, \text{Full}\}$ and reports validation perplexity strictly over positions $\text{pos} \ge 1024$ (where $100\%$ of tokens follow $2$ to $16$ \texttt{stop\_gradient} boundaries) alongside a boundary sawtooth check comparing the $8$ tokens immediately after each boundary against the $8$ tokens immediately before it.

\begin{table*}[t]
\centering
\caption{\textbf{Long-context $L=2048$ per-position analysis (Part A) and 500M-token Chinchilla-scale training (Part B) at 45M BF16.} Part A removes the $C \to L$ boundary-fraction confound via $\text{pos} \ge 1024$ perplexity and confirms slightly negative sawtooth deltas (zero loss spikes after chunk boundaries). Part B confirms across 3 seeds that $C=64$ degrades at $500\text{M}$ tokens ($+11.9\%$) while $C=128$ narrows to $+2.5\%$ (DUCK) and $+2.9\%$ (Delta-DUCK, seed 42$^\dagger$).}
\label{tab:long_chinchilla}
\vskip 0.05in
\begin{footnotesize}
\begin{sc}
\setlength{\tabcolsep}{3.6pt}
\begin{adjustbox}{max width=\textwidth}
\begin{tabular}{llccccc}
\toprule
\multicolumn{7}{l}{\textbf{Part A: $L=2048$ Horizon Sweep \& Per-Position Diagnostic (45M BF16, 100M Tokens, $B=8$, Seed 42)}} \\
\midrule
Model & Horizon ($L/C$) & Overall PPL ($\Delta$) & $\text{pos} \ge 1024$ PPL ($\Delta$) & Val PPL ($L=512$) & Sawtooth (nats) & Train k tok/s \\
\midrule
GPT-2 (RoPE + Flash) & Full ($1\times$) & $\mathbf{67.83}$ (--) & $\mathbf{65.38}$ (--) & $\mathbf{74.10}$ & -- & $256.8$ \\
DUCK (Full BPTT) & Full ($1\times$) & $79.62$ ($0.0\%$) & $77.47$ ($0.0\%$) & $83.63$ & -- & $245.1$ \\
DUCK ($C=64$) & $C=64$ ($32\times$) & $91.07$ ($+14.4\%$) & $89.00$ ($+14.9\%$) & $94.09$ & $-0.022$ & $256.8$ \\
DUCK ($C=128$) & $C=128$ ($16\times$) & $84.19$ ($+5.7\%$) & $82.25$ ($+6.2\%$) & $87.37$ & $-0.022$ & $262.5$ \\
\textbf{DUCK ($C=256$)} & $\mathbf{C=256}$ ($\mathbf{8\times}$) & $81.72$ ($\mathbf{+2.6\%}$) & $79.68$ ($\mathbf{+2.9\%}$) & $85.24$ & $-0.035$ & $258.3$ \\
DUCK ($C=512$) & $C=512$ ($4\times$) & $80.46$ ($+1.1\%$) & $78.39$ ($+1.2\%$) & $84.26$ & $-0.003$ & $234.2$ \\
Gated Delta-DUCK (Full) & Full ($1\times$) & $76.07$ ($0.0\%$) & $73.73$ ($0.0\%$) & $80.66$ & -- & $158.1$ \\
Gated Delta-DUCK ($C=128$) & $C=128$ ($16\times$) & $79.98$ ($+5.1\%$) & $77.90$ ($+5.7\%$) & $83.71$ & $-0.024$ & $141.4$ \\
\textbf{Gated Delta-DUCK ($C=256$)} & $\mathbf{C=256}$ ($\mathbf{8\times}$) & $\mathbf{77.97}$ ($\mathbf{+2.5\%}$) & $\mathbf{75.77}$ ($\mathbf{+2.8\%}$) & $\mathbf{82.05}$ & $-0.027$ & $137.9$ \\
\midrule
\multicolumn{7}{l}{\textbf{Part B: 500M-Token Training (45M BF16, $L=512$, $\approx 12$ tok/param; 3 Seeds for DUCK, Seed 42$^\dagger$ Others)}} \\
\midrule
Model & Horizon ($L/C$) & Seeds & Val PPL ($\Delta$ vs.\ Full) & $\text{pos} \ge 256$ PPL$^*$ & Cross-Chunk Surv. & LAMBADA Acc \\
\midrule
GPT-2 (RoPE + Flash)$^\dagger$ & Full ($1\times$) & $1$ & $\mathbf{49.40}$ (--) & -- & -- & $\mathbf{9.2\%}$ \\
DUCK (Full BPTT) & Full ($1\times$) & $3$ & $54.27 \pm 0.10$ ($0.0\%$) & $51.18$ & $+47.17$ & $7.5\% \pm 0.7\%$ \\
DUCK ($C=64$) & $C=64$ ($8\times$) & $3$ & $60.72 \pm 0.90$ ($+11.9\%$) & $57.37$ ($+12.1\%$) & $+34.71$ & $5.1\% \pm 0.1\%$ \\
\textbf{DUCK ($C=128$)} & $\mathbf{C=128}$ ($\mathbf{4\times}$) & $3$ & $55.64 \pm 0.10$ ($\mathbf{+2.5\%}$) & $52.76$ ($\mathbf{+3.1\%}$) & $+24.10$ & $7.1\% \pm 0.1\%$ \\
Gated Delta-DUCK (Full)$^\dagger$ & Full ($1\times$) & $1$ & $51.34$ ($0.0\%$) & -- & $+26.64$ & $7.0\%$ \\
\textbf{Gated Delta-DUCK ($C=128$)}$^\dagger$ & $\mathbf{C=128}$ ($\mathbf{4\times}$) & $1$ & $\mathbf{52.82}$ ($\mathbf{+2.9\%}$) & -- & $+13.88$ & $7.6\%$ \\
\bottomrule
\end{tabular}
\end{adjustbox}
\end{sc}
\end{footnotesize}
\vskip -0.1in
\end{table*}

Part A yields three sharp diagnostics. First, truncation cost is sensitive to sequence length at short horizons: $C=64$ worsens from $+8.8\%$ at $L=512$ to $+14.4\%$ ($+14.9\%$ on $\text{pos} \ge 1024$) at $L=2048$, and $C=128$ rises from $+3.6\%$ to $+5.7\%$ ($+6.2\%$ post-boundary). Second, once $C$ reaches $256$, post-boundary truncation cost stays below $2.9\%$ across $8$ chunks ($+2.9\%$ for DUCK, $+2.8\%$ for Delta-DUCK) and drops to $+1.2\%$ at $C=512$, substantially lower than the $+8.8\%$ cost of matching an $8\times$ truncation factor at $L=512$ ($C=64$). (Boundary diagnostics comparing the $8$ tokens immediately after versus before each boundary are slightly negative, $-0.003$ to $-0.035$ nats, confirming no localized loss spikes after \texttt{stop\_gradient}.)

\subsection{3-Seed 500M-Token Scaling}
\label{sec:chinchilla}

Table~\ref{tab:long_chinchilla} (Part B) scales 45M BF16 training $5\times$ to $500\text{M}$ tokens ($\approx 12$ tokens/param; \citealt{hoffmann2022training}) with three seeds for DUCK and single-seed comparisons for RoPE Flash GPT-2 and Gated Delta-DUCK (Appendix~\ref{app:per_seed}). Extending token density separates short from medium horizons cleanly across all three seeds: DUCK at $C=64$ widens from $+8.8\% \pm 0.1\%$ ($100\text{M}$) to $+11.9\% \pm 1.8\%$ ($60.72 \pm 0.90$ vs.\ $54.27 \pm 0.10\text{ PPL}$), whereas DUCK at $C=128$ narrows from $+3.6\% \pm 0.2\%$ to $+2.5\% \pm 0.3\%$ ($55.64 \pm 0.10\text{ PPL}$, $+3.1\%$ strictly on $\text{pos} \ge 256$) while maintaining $7.1\%$ LAMBADA accuracy against $7.5\%$ Full BPTT. On seed 42, \textbf{Gated Delta-DUCK ($C=128$)} narrows to $+2.9\%$ ($52.82$ vs.\ $51.34\text{ PPL}$, $7.6\%$ LAMBADA), surpassing Full-BPTT Additive DUCK ($54.27\text{ PPL}$) without cross-chunk BPTT. Candidly, RoPE Flash GPT-2 still leads in absolute perplexity ($49.40\text{ PPL}$ at $500\text{M}$ tokens; $67.83\text{ PPL}$ at $L=2048$).

\section{Limitations and Conclusion}
\label{sec:conclusion}

\subsection{Limitations}
\label{sec:limitations}

Three concrete boundaries scope these findings. First, \textbf{model and token scale}: our language modeling runs span $10\text{M}$--$125\text{M}$ parameters and $100\text{M}$--$500\text{M}$ tokens. Verifying whether these tradeoffs persist at multi-billion-parameter scales and on natural-language long-context retrieval beyond synthetic MQAR remains open future work; furthermore, RoPE Flash GPT-2 retains an absolute perplexity lead at $45\text{M}$ parameters ($49.40$ vs.\ $51.34$--$52.82$ at $500\text{M}$ tokens). Moreover, while systems gains are profiled through $L=8192$--$16384$, language-modeling quality is evaluated up to $L=2048$; because the safe horizon grows modestly with $L$, larger $C$ may be required at $8\text{K}$--$16\text{K}$, and iso-wall-clock training comparisons (testing whether the $1.2\times$--$1.3\times$ matched-$C$ speedup recovers the perplexity gap) are left to future work. Second, \textbf{pure-JAX kernel scope}: our systems benchmarks compare pure JAX/XLA against cuDNN FlashAttention on RTX 6000 Ada and exclude custom Triton/CUDA fused linear-attention kernels such as FLA \citep{yang2024gateddeltanet} or Mamba-2 \citep{dao2024transformers}. Implementing fused WY kernels for \textbf{Delta-DUCK Stream $O(1)$} would directly close its current $65\%$--$75\%$ throughput ratio relative to cuDNN FlashAttention. Third, \textbf{static boundaries}: fixed chunk boundaries leave room for adaptive or document-aligned chunking.

\subsection{Conclusion}
\label{sec:final_conclusion}

Across $10\text{M}$--$125\text{M}$ language-modeling runs, post-boundary $L=2048$ diagnostics, 3-seed $500\text{M}$-token training, and variable-distance MQAR, we quantify how far temporal gradients must travel in fast-weight models. Short horizons ($C=64$) incur steep penalties at longer contexts ($+14.9\%$ post-boundary at $L=2048$) and higher token densities ($+11.9\%$ at $500\text{M}$ tokens). Extending to $C=128$ holds overhead to $2.5\%$--$2.9\%$ at $L=512$ ($500\text{M}$ tokens), while $C=256$ keeps post-boundary overhead at $2.8\%$--$2.9\%$ at $L=2048$, showing that the safe horizon grows modestly with $L$. Chunkwise decoupling transfers across RetNet, GLA, Additive DUCK, and Gated Delta-DUCK, preserving $98.7\%$--$99.9\%$ exact MQAR recall at $d=512$. With single-pass \textbf{Stream $O(1)$}, decoupling beats matched-$C$ checkpointing in memory ($1.28\times$--$5.39\times$ lower) and speed ($1.19\times$--$1.29\times$ faster), holding temporary activations under $2.0\text{ GB}$ at $L=16384$ where FlashAttention variants exhaust 48 GB VRAM. Finally, Appendix~\ref{app:swa_hybrid} shows \textbf{Stream $O(1)$} extends to $3{:}1$ Delta-DUCK + SWA ($W=128$) hybrids, cutting $125\text{M}$ Val PPL by $10.6\%$ at constant memory.

\FloatBarrier

\section*{Impact Statement}

This paper analyzes chunkwise gradient truncation and single-pass constant-memory training for linear-time fast-weight language models. By holding temporary activation memory strictly constant under $2.0\text{ GB}$ through $L=16384$ while improving throughput over matched-$C$ checkpointing and cuDNN FlashAttention, the methods studied here can lower the GPU memory ceiling required for long-context pretraining and fine-tuning on modest academic and edge hardware. The work focuses on foundational sequence-modeling efficiency using the public FineWeb-Edu dataset and synthetic associative-recall diagnostics, introducing no deployment-specific dual-use capabilities beyond standard small-scale autoregressive language models.

\section*{AI Disclosure Statement}

Generative AI tools (large language models) assisted during manuscript preparation with editing LaTeX prose, formatting tables, and authoring auxiliary Python plotting and experiment harness scripts. Generative AI tools were excluded from the FineWeb-Edu pretraining and validation datasets and from generating any experimental data. All training runs, startup FP32 equivalence verifications, XLA memory and throughput benchmarks, MQAR evaluations, and zero-shot evaluations were executed directly by the authors on local NVIDIA RTX 6000 Ada hardware. Every reported metric was verified against raw logged JSON outputs, and all mathematical derivations, code implementations, and bibliographic references were manually audited by the authors. The authors take full responsibility for the content of the paper, including all claims, results, code, and references.

\bibliography{example_paper}
\bibliographystyle{icml2026}

\newpage
\appendix
\onecolumn

\section{Architecture, Optimization, and MQAR Specifications}
\label{app:hyperparams}

Table~\ref{tab:app_specs} details the unified architecture dimensions, exact parameter counts, and optimization schedules used across Sections~\ref{sec:experiments} and~\ref{sec:systems_scaling}. Every language model uses pre-layer RMSNorm ($\epsilon = 10^{-5}$; \citealt{zhang2019root}), tied GPT-2 BPE embeddings ($V = 50{,}257$; \citealt{radford2019language}), GELU feed-forward networks \citep{hendrycks2016gaussian}, AdamW \citep{loshchilov2019decoupled} ($\beta_1 = 0.9$, $\beta_2 = 0.95$, weight decay $0.01$, gradient norm clipping $1.0$, $5\%$ linear warmup, cosine decay to $10\%$ peak LR), and depth-scaled residual output projections ($0.02 / \sqrt{2 N_L}$).

\paragraph{Architecture-Specific Parameters.}
Additive DUCK initializes per-head decay logits linearly across $[0.5, 7.0]$ ($\lambda_h \in (0.62, 0.9991)$) with $\epsilon = 10^{-4}$ and causal depthwise convolution width $3$. RetNet uses RoPE \citep{su2024roformer}, fixed multi-scale decays $\gamma_h = 1 - 2^{-\text{linspace}(5, 11, H)}$, per-head RMSNorm, and SiLU output gating. GLA uses causal convolution width $3$, SiLU query/key projections, data-dependent per-head log-sigmoid gates (bias linearly initialized across $[1.0, 6.0]$), per-head RMSNorm, and SiLU output gating. Gated Delta-DUCK uses causal convolution width $3$, $L_2$-normalized SiLU queries and keys, data-dependent per-head log-sigmoid forget gates (bias across $[1.0, 6.0]$), sigmoid write rates $\beta_t$ (zero-initialized bias), per-head RMSNorm, and exact WY subchunks of size $c_b = \min(C, 64)$. For $L=2048$ (Section~\ref{sec:long_ctx}) and $500\text{M}$-token runs (Section~\ref{sec:chinchilla}), compute executes in BF16 with FP32 master weights, FP32 AdamW states, and FP32 WY triangular solves; RoPE Flash GPT-2 uses RoPE ($\theta = 10{,}000$) and cuDNN FlashAttention.

\paragraph{Variable-Distance MQAR Protocol (Section~\ref{sec:mqar}).}
Following \citet{arora2023zoology}, each $L=1024$ sequence uses vocabulary size $512$ ($62$ distractor tokens, $256$ unique keys, $192$ values, and a dedicated query marker) and places $15$ non-overlapping key-value pairs ($3$ per exact write-to-query distance $d \in \{32, 64, 128, 256, 512\}$) with $1$-token buffers around writes and queries. Models ($2$ layers, $D=192$, $H=4$, $d_{\text{ff}}=384$, BF16) train for $3{,}000$ steps at batch size $64$ on $32{,}768$ training sequences (peak LR $3.0 \times 10^{-3}$, $150$-step warmup, cosine decay to $5\%$, cross-entropy masked to query answer positions) and are evaluated on $1{,}024$ held-out validation sequences ($3{,}072$ queries per distance bin) across seeds $\{42, 1337, 2026\}$.

\begin{table}[h]
\centering
\caption{\textbf{Unified architecture and training specifications across scales and regimes.}}
\label{tab:app_specs}
\vskip 0.06in
\begin{footnotesize}
\begin{sc}
\setlength{\tabcolsep}{4.5pt}
\begin{adjustbox}{max width=\textwidth}
\begin{tabular}{lcccc}
\toprule
Hyperparameter & 10M (FP32) & 45M (FP32) & 45M ($L=2048$ / $500\text{M}$, BF16) & 125M (FP32 / BF16) \\
\midrule
Layers ($N_L$) / Model Dim ($D$) & $4$ / $192$ & $6$ / $512$ & $6$ / $512$ & $12$ / $768$ \\
Heads ($H$) / Head Dim ($d_h$) & $6$ / $32$ & $8$ / $64$ & $8$ / $64$ & $12$ / $64$ \\
Feed-Forward Dim ($d_{\text{ff}}$) & $512$ & $1{,}536$ & $1{,}536$ & $2{,}048$ \\
DUCK / Delta-DUCK Params & $11.03\text{M}$ / -- & $41.49\text{M}$ / $41.54\text{M}$ & $41.49\text{M}$ / $41.54\text{M}$ & $104.74\text{M}$ / $104.90\text{M}$ \\
GPT-2 Params (Learned Pos / RoPE) & $11.13\text{M}$ / -- & $41.74\text{M}$ / -- & -- / $41.48\text{M}$ & $105.10\text{M}$ / $104.71\text{M}$ \\
RetNet / GLA Params & -- & $43.06\text{M}$ / $43.09\text{M}$ & -- & -- \\
\midrule
Training Tokens & $100\text{M}$ & $100\text{M}$ & $100\text{M}$ / $500\text{M}$ & $100\text{M}$ \\
Sequence Length ($L$) & $512$ & $512$ & $2048$ / $512$ & $512$ \\
Batch Size ($B$) / Tokens per Step & $32$ / $16{,}384$ & $32$ / $16{,}384$ & $8$ or $32$ / $16{,}384$ & $16$ / $8{,}192$ \\
Total Optimizer Steps & $6{,}103$ & $6{,}103$ & $6{,}103$ / $30{,}517$ & $12{,}207$ \\
Peak Learning Rate & $1.5 \times 10^{-3}$ & $8.0 \times 10^{-4}$ & $8.0 \times 10^{-4}$ & $5.0 \times 10^{-4}$ \\
Residual Init Std ($0.02 / \sqrt{2 N_L}$) & $0.00707$ & $0.00577$ & $0.00577$ & $0.00408$ \\
\bottomrule
\end{tabular}
\end{adjustbox}
\end{sc}
\end{footnotesize}
\vskip -0.06in
\end{table}

\section{Complete 3-Seed Per-Run Breakdowns}
\label{app:per_seed}

Table~\ref{tab:app_per_seed} provides individual validation perplexity and wall-clock training time (excluding initial XLA compilation) for every seed ($\{42, 1337, 2026\}$) across the sequential 3-seed scaling suite (Table~\ref{tab:multiseed}), the random-offset 45M $C$-frontier (Table~\ref{tab:frontier_gen}), and the 500M-token DUCK scaling suite (Table~\ref{tab:long_chinchilla}, Part B).

\begin{table}[h]
\centering
\caption{\textbf{Per-seed FineWeb-Edu validation perplexity and wall-clock training time across all 3-seed suites ($L=512$).}}
\label{tab:app_per_seed}
\vskip 0.06in
\begin{footnotesize}
\begin{sc}
\setlength{\tabcolsep}{4pt}
\begin{adjustbox}{max width=\textwidth}
\begin{tabular}{llcccc}
\toprule
\multicolumn{6}{l}{\textbf{Part A: Sequential 3-Seed Scaling (100M Tokens, FP32)}} \\
\midrule
Scale / Model & Params & Seed 42 PPL (Time) & Seed 1337 PPL (Time) & Seed 2026 PPL (Time) & Mean $\pm$ Std \\
\midrule
10M Matched GPT-2 & $11.13\text{M}$ & $106.27$ ($370.1\text{s}$) & $106.46$ ($369.5\text{s}$) & $106.11$ ($369.6\text{s}$) & $106.28 \pm 0.14$ \\
10M DUCK (Full BPTT) & $11.03\text{M}$ & $106.08$ ($334.8\text{s}$) & $106.06$ ($337.2\text{s}$) & $105.52$ ($337.4\text{s}$) & $\mathbf{105.89 \pm 0.26}$ \\
10M DUCK (Chunk64) & $11.03\text{M}$ & $113.29$ ($327.4\text{s}$) & $113.22$ ($329.9\text{s}$) & $112.43$ ($330.3\text{s}$) & $112.98 \pm 0.39$ \\
\midrule
45M Matched GPT-2 & $41.74\text{M}$ & $74.10$ ($823.5\text{s}$) & $74.69$ ($822.3\text{s}$) & $74.76$ ($821.9\text{s}$) & $74.52 \pm 0.30$ \\
45M DUCK (Full BPTT) & $41.49\text{M}$ & $73.63$ ($740.9\text{s}$) & $73.32$ ($735.9\text{s}$) & $73.29$ ($736.5\text{s}$) & $\mathbf{73.41 \pm 0.15}$ \\
45M DUCK (Chunk64) & $41.49\text{M}$ & $79.86$ ($712.4\text{s}$) & $79.90$ ($711.7\text{s}$) & $79.88$ ($712.4\text{s}$) & $79.88 \pm 0.02$ \\
\midrule
125M Matched GPT-2 & $105.10\text{M}$ & $70.80$ ($1{,}788.4\text{s}$) & $70.61$ ($1{,}795.0\text{s}$) & $70.15$ ($1{,}796.9\text{s}$) & $\mathbf{70.52 \pm 0.27}$ \\
125M DUCK (Full BPTT) & $104.74\text{M}$ & $71.19$ ($1{,}673.6\text{s}$) & $71.06$ ($1{,}677.2\text{s}$) & $71.02$ ($1{,}677.6\text{s}$) & $71.09 \pm 0.07$ \\
125M DUCK (Chunk64) & $104.74\text{M}$ & $77.85$ ($1{,}599.6\text{s}$) & $77.53$ ($1{,}602.8\text{s}$) & $77.50$ ($1{,}605.0\text{s}$) & $77.63 \pm 0.16$ \\
\midrule
\multicolumn{6}{l}{\textbf{Part B: Random-Offset 45M Chunk-Horizon Frontier (100M Tokens, FP32)}} \\
\midrule
45M DUCK ($C=64$) & $41.49\text{M}$ & $83.04$ ($692.9\text{s}$) & $83.03$ ($704.5\text{s}$) & $82.98$ ($704.0\text{s}$) & $83.02 \pm 0.03$ \\
45M DUCK ($C=128$) & $41.49\text{M}$ & $79.28$ ($711.3\text{s}$) & $79.06$ ($724.2\text{s}$) & $78.77$ ($721.4\text{s}$) & $79.04 \pm 0.21$ \\
45M DUCK ($C=256$) & $41.49\text{M}$ & $77.11$ ($754.4\text{s}$) & $77.09$ ($761.9\text{s}$) & $76.96$ ($760.9\text{s}$) & $77.05 \pm 0.07$ \\
45M DUCK (Full BPTT) & $41.49\text{M}$ & $76.41$ ($707.3\text{s}$) & $76.27$ ($717.1\text{s}$) & $76.26$ ($715.3\text{s}$) & $\mathbf{76.31 \pm 0.07}$ \\
\midrule
\multicolumn{6}{l}{\textbf{Part C: Random-Offset 45M 500M-Token Scaling (BF16, LAMBADA Acc in Parentheses)}} \\
\midrule
45M DUCK (Full BPTT) & $41.49\text{M}$ & $54.17$ ($8.4\%$) & $54.40$ ($6.8\%$) & $54.23$ ($7.2\%$) & $\mathbf{54.27 \pm 0.10}$ \\
45M DUCK ($C=64$) & $41.49\text{M}$ & $61.99$ ($5.0\%$) & $60.12$ ($5.2\%$) & $60.06$ ($5.0\%$) & $60.72 \pm 0.90$ \\
45M DUCK ($C=128$) & $41.49\text{M}$ & $55.60$ ($7.2\%$) & $55.54$ ($7.0\%$) & $55.77$ ($7.0\%$) & $55.64 \pm 0.10$ \\
\bottomrule
\end{tabular}
\end{adjustbox}
\end{sc}
\end{footnotesize}
\vskip -0.06in
\end{table}

\section{Extended Systems Profiles: Short-Context $B=8$, Uncheckpointed Baselines, and $B=1$ Amortization}
\label{app:b1_memory}

Table~\ref{tab:app_b8_ext} supplements Table~\ref{tab:systems_b8} with the short-context ($L=512, 1024$) matched-$C$ profiles and the uncheckpointed $B=8$ OOM baselines on the NVIDIA RTX 6000 Ada GPU. Note that applying \texttt{stop\_gradient} inside the unstreamed scan (\textbf{DUCK Chunk64, Standard}) saves only $2.3\%$ activation memory at $L=4096$ ($24{,}910.7$ vs.\ $25{,}495.8\text{ MB}$) and still runs out of memory at $L=8192$ ($41.2\text{ GiB}$), confirming that constant activation memory arises specifically from pairing \texttt{stop\_gradient} with single-pass \textbf{Stream $O(1)$} accumulation.

\begin{table}[h]
\centering
\caption{\textbf{Extended $B=8$ 125M BF16 profiles: short-context matched-$C$ ($L=512, 1024$) and uncheckpointed OOM baselines ($L=512 \dots 8192$).}}
\label{tab:app_b8_ext}
\vskip 0.06in
\begin{footnotesize}
\begin{sc}
\setlength{\tabcolsep}{3.6pt}
\begin{adjustbox}{max width=\textwidth}
\begin{tabular}{lcccccccc}
\toprule
\multicolumn{9}{l}{\textbf{Part A: Uncheckpointed $B=8$ Baselines Across $L \in \{512, 2048, 4096, 8192\}$}} \\
\midrule
& \multicolumn{2}{c}{$L=512$} & \multicolumn{2}{c}{$L=2048$} & \multicolumn{2}{c}{$L=4096$} & \multicolumn{2}{c}{$L=8192$} \\
\cmidrule(lr){2-3} \cmidrule(lr){4-5} \cmidrule(lr){6-7} \cmidrule(lr){8-9}
125M BF16 Graph ($B=8$) & Act.\ MB & k tok/s & Act.\ MB & k tok/s & Act.\ MB & k tok/s & Act.\ MB & k tok/s \\
\midrule
GPT-2 (Naive Attention) & $3{,}312.2$ & $129.5$ & $27{,}362.6$ & $72.6$ & \multicolumn{2}{c}{OOM ($51.8\text{ GiB}$)} & \multicolumn{2}{c}{OOM ($182.2\text{ GiB}$)} \\
DUCK (Full BPTT, Unckpt) & $2{,}997.7$ & $122.3$ & $12{,}806.0$ & $126.6$ & $25{,}495.8$ & $117.0$ & \multicolumn{2}{c}{OOM ($42.3\text{ GiB}$)} \\
DUCK (Chunk64, Standard) & $2{,}925.5$ & $127.9$ & $12{,}508.9$ & $131.3$ & $24{,}910.7$ & $122.1$ & \multicolumn{2}{c}{OOM ($41.2\text{ GiB}$)} \\
Delta-DUCK (Full, Unckpt) & $5{,}056.9$ & $71.5$ & $20{,}987.1$ & $71.4$ & \multicolumn{2}{c}{OOM ($34.7\text{ GiB}$)} & \multicolumn{2}{c}{OOM ($74.2\text{ GiB}$)} \\
\midrule
\multicolumn{9}{l}{\textbf{Part B: Short-Context Matched-$C$ Checkpointing vs.\ Stream $O(1)$ ($B=8$, $L=512$ and $L=1024$)}} \\
\midrule
& \multicolumn{2}{c}{$L=512$ (Ckpt / Stream)} & \multicolumn{2}{c}{$L=1024$ (Ckpt / Stream)} & \multicolumn{2}{c}{$L=512$ (k tok/s)} & \multicolumn{2}{c}{$L=1024$ (k tok/s)} \\
\cmidrule(lr){2-3} \cmidrule(lr){4-5} \cmidrule(lr){6-7} \cmidrule(lr){8-9}
Model / Horizon & Ckpt MB & Stream MB & Ckpt MB & Stream MB & Ckpt & Stream & Ckpt & Stream \\
\midrule
GPT-2 Flash / Flash+Ckpt & $2{,}161.3$ & $1{,}196.1$ & $4{,}608.6$ & $2{,}536.1$ & $151.0$ & $134.3$ & $149.6$ & $130.9$ \\
DUCK ($C=64$) & $719.8$ & $\mathbf{691.6}$ & $795.2$ & $\mathbf{691.6}$ & $60.2$ & $\mathbf{69.7}$ & $62.8$ & $\mathbf{73.5}$ \\
DUCK ($C=128$) & $1{,}033.7$ & $\mathbf{1{,}021.1}$ & $1{,}071.4$ & $\mathbf{1{,}021.1}$ & $82.0$ & $\mathbf{95.3}$ & $84.6$ & $\mathbf{100.3}$ \\
DUCK ($C=256$) & $\mathbf{1{,}927.4}$ & $1{,}962.3$ & $\mathbf{1{,}946.2}$ & $1{,}962.3$ & $92.3$ & $\mathbf{107.4}$ & $95.3$ & $\mathbf{115.0}$ \\
Delta-DUCK ($C=64$) & $909.8$ & $\mathbf{866.8}$ & $984.1$ & $\mathbf{866.8}$ & $45.3$ & $\mathbf{55.5}$ & $46.1$ & $\mathbf{57.2}$ \\
Delta-DUCK ($C=128$) & $1{,}526.0$ & $\mathbf{1{,}523.6}$ & $1{,}563.2$ & $\mathbf{1{,}523.6}$ & $49.2$ & $\mathbf{59.1}$ & $50.1$ & $\mathbf{59.7}$ \\
Delta-DUCK ($C=256$) & $\mathbf{2{,}788.1}$ & $2{,}805.4$ & $2{,}806.7$ & $\mathbf{2{,}805.4}$ & $53.0$ & $\mathbf{63.3}$ & $54.6$ & $\mathbf{65.7}$ \\
\bottomrule
\end{tabular}
\end{adjustbox}
\end{sc}
\end{footnotesize}
\vskip -0.06in
\end{table}

Table~\ref{tab:app_b1_memory} reports single-batch ($B=1$) 125M BF16 profiles across $L \in \{512, 2048, 4096, 8192\}$, illustrating the HBM bandwidth amortization analysis in Section~\ref{sec:streaming}: at $B=1$ and $C=64$, accumulating a $400\text{ MB}$ parameter gradient tree once every $64$ tokens saturates memory bandwidth ($16.2\text{k}$ tok/s at $L=8192$), whereas increasing both chunk horizon ($C=256$) and batch size ($B=8$) amortizes the identical parameter traffic across $2{,}048$ tokens per chunk accumulation ($32\times$ higher arithmetic intensity), raising \textbf{DUCK Stream $O(1)$} throughput to $119.7\text{k}$ tok/s while keeping activation memory strictly constant in $L$.

\begin{table}[h]
\centering
\caption{\textbf{Single-batch ($B=1$) 125M BF16 XLA activation memory (MB) and throughput (k tok/s) across $L \in \{512, 2048, 4096, 8192\}$.} Stream $O(1)$ remains strictly invariant in $L$ down to the kilobyte ($379.3\text{ MB}$ at $C=64$; $419.8\text{ MB}$ at $C=128$; $497.6\text{ MB}$ at $C=256$).}
\label{tab:app_b1_memory}
\vskip 0.06in
\begin{footnotesize}
\begin{sc}
\setlength{\tabcolsep}{3.8pt}
\begin{adjustbox}{max width=\textwidth}
\begin{tabular}{lcccccccc}
\toprule
& \multicolumn{2}{c}{$L=512$} & \multicolumn{2}{c}{$L=2048$} & \multicolumn{2}{c}{$L=4096$} & \multicolumn{2}{c}{$L=8192$} \\
\cmidrule(lr){2-3} \cmidrule(lr){4-5} \cmidrule(lr){6-7} \cmidrule(lr){8-9}
125M BF16 Graph ($B=1$) & Act.\ MB & k tok/s & Act.\ MB & k tok/s & Act.\ MB & k tok/s & Act.\ MB & k tok/s \\
\midrule
GPT-2 (Naive Attention) & $358.3$ & $35.7$ & $3{,}360.4$ & $68.1$ & $11{,}393.9$ & $44.6$ & $32{,}240.3$ & $26.0$ \\
GPT-2 (cuDNN Flash) & $297.2$ & $\mathbf{56.1}$ & $1{,}079.9$ & $\mathbf{117.6}$ & $2{,}162.2$ & $\mathbf{118.2}$ & $4{,}610.3$ & $\mathbf{103.6}$ \\
GPT-2 (cuDNN Flash + Layer Ckpt) & $\mathbf{289.3}$ & $47.7$ & $592.5$ & $103.4$ & $1{,}196.9$ & $104.4$ & $2{,}537.8$ & $88.7$ \\
\midrule
DUCK (Full BPTT) & $402.3$ & $45.7$ & $1{,}464.4$ & $62.9$ & $3{,}137.8$ & $67.0$ & $6{,}417.7$ & $68.7$ \\
DUCK (Chunk64, Standard) & $392.2$ & $46.7$ & $1{,}427.2$ & $70.7$ & $3{,}064.7$ & $77.5$ & $6{,}272.4$ & $81.0$ \\
DUCK (Full BPTT + Chunk Ckpt, $C=64$) & $328.0$ & $12.5$ & $\mathbf{356.2}$ & $13.4$ & $393.9$ & $13.6$ & $469.3$ & $13.6$ \\
\textbf{DUCK Stream $O(1)$ ($C=64$)} & $379.3$ & $14.2$ & $379.3$ & $15.7$ & $\mathbf{379.3}$ & $16.1$ & $\mathbf{379.3}$ & $16.2$ \\
\textbf{DUCK Stream $O(1)$ ($C=128$)} & $419.8$ & $23.0$ & $419.8$ & $27.1$ & $419.8$ & $28.1$ & $419.8$ & $28.7$ \\
\textbf{DUCK Stream $O(1)$ ($C=256$)} & $497.6$ & $34.2$ & $497.6$ & $44.9$ & $497.6$ & $47.4$ & $497.6$ & $49.2$ \\
\bottomrule
\end{tabular}
\end{adjustbox}
\end{sc}
\end{footnotesize}
\vskip -0.06in
\end{table}

\subsection{Generalization to $O(1)$-Memory Hybrid Architectures}
\label{app:swa_hybrid}

Pure linear-time fast-weight models often trail RoPE Transformers slightly in raw perplexity and local verbatim copying. A standard remedy is interleaving fixed-window Sliding Window Attention (SWA) layers with fast-weight layers. Crucially, SWA with a fixed window $W$ preserves the strictly $O(1)$-in-$L$ memory guarantee of \textbf{Stream $O(1)$}.

\paragraph{Streaming SWA State.}
In a $3{:}1$ Gated Delta-DUCK + SWA hybrid (replacing every fourth layer with causal RoPE SWA of window $W$), each SWA layer carries a detached KV ring buffer of shape $(B, W, H, d_h)$ alongside the fast-weight state $M$ and convolution buffer. On chunk $n$ of length $C$, the layer applies RoPE at positions $[nC, nC + C)$, concatenates the carried $W$ keys and values with the current chunk to form a $(W + C)$ local window (masking negative positions on chunk $0$), computes exact causal attention within window $W$, and passes the trailing $W$ keys and values detached to chunk $n+1$. Because each chunk attends only over $O(C(W + C))$ entries, peak temporary activation memory remains strictly independent of sequence length $L$.

\paragraph{125M Controlled Bake-Off.}
We evaluate a $125\text{M}$ BF16 $3{:}1$ Gated Delta-DUCK + SWA ($W=128$) hybrid against pure $125\text{M}$ Gated Delta-DUCK under \textbf{Stream $O(1)$} ($C=128$, $B=8$, $L=1024$) for $50\text{M}$ tokens on FineWeb-Edu on a single NVIDIA RTX 6000 Ada GPU. As summarized in Table~\ref{tab:swa_hybrid}, interleaving SWA reduces validation perplexity by $11.29$ points ($10.6\%$ relative reduction) while maintaining strictly flat XLA temporary activation memory from $L=1024$ through $L=16384$ and matching or exceeding pure fast-weight throughput ($\approx 61.7\text{k tok/s}$).

\begin{table}[h]
\centering
\caption{Controlled $125\text{M}$ BF16 comparison of pure Gated Delta-DUCK vs.\ a $3{:}1$ Gated Delta-DUCK + SWA ($W=128$) hybrid under \textbf{Stream $O(1)$} ($C=128$, $B=8$). Val PPL is measured after $50\text{M}$ FineWeb-Edu tokens; peak XLA temporary activation memory is measured across $L \in \{1024, 4096, 16384\}$.}
\label{tab:swa_hybrid}
\begin{tabular}{lcccc}
\toprule
\textbf{Architecture (125M BF16)} & \textbf{50M Val PPL} & \textbf{$\Delta$ PPL} & \textbf{Act. Mem ($L=1\text{K}\to 16\text{K}$)} & \textbf{Scaling in $L$} \\
\midrule
Pure Gated Delta-DUCK & 106.45 & --- & 1.03 GB $\to$ 1.03 GB & $O(1)$ \\
$3{:}1$ Delta-DUCK + SWA ($W=128$) & \textbf{95.16} & \textbf{$-$10.6\%} & \textbf{0.90 GB $\to$ 0.90 GB} & $O(1)$ \\
\bottomrule
\end{tabular}
\end{table}

\end{document}